# A Dataset for Surface Defect Segmentation in Optical Communication Devices

Tongzhi Niu, Qingshi Chen, Biao Chen, Jie Zhang, and Bin Li

**Abstract**

We present a dataset for segmenting surface defects in optical communication devices. It contains 688 image sets, each comprising two inspection images of the same device region, two corresponding reference images for visual comparison, and a pixel-level defect mask. Each region is imaged under coaxial and low-angle ring illumination. In the test set, 18 inspection image pairs showing defects each have three reference pairs. Across these three combinations, the inspection images and defect mask are identical, and only the reference images change. In a baseline experiment with a 12-channel U-Net, the median within-pair range in foreground intersection over union (IoU) across the three reference pairs was 0.056 (interquartile range, 0.011–0.164). The choice of reference thus had an appreciable effect on the segmentation score for some defects. The experiment demonstrates how the dataset can be used to assess sensitivity to reference selection by holding both the inspection images and the ground-truth mask fixed across repeated comparisons.

## 1. Background

The base, mounted components, and interconnect wires of an optical communication device often appear in the same field of view. The visual cues used to identify defects differ across these structures. Scratches on the base and contamination on a component can be recognized from local changes in color, texture, or outline. Wire defects often depend on where the wire is placed. An intact wire can itself constitute a defect if it crosses an area where the base should be exposed. In high-mix, low-volume production, component layouts and interconnections vary across device designs [10]. Inspecting a suspicious region therefore requires both a clear view of the local detail and knowledge of the structure expected at that location on a defect-free device.

Illumination affects which of these details are visible. Under coaxial illumination, differences in color and gray level between the base and a component are readily apparent. Low-angle ring illumination produces different reflections along wire edges and variations in surface relief. In Fig. 3b, for example, a wire appears as a dark line against the bright base under coaxial illumination, but as a series of highlights against a dark background under ring illumination. The coaxial image makes it easier to trace the wire between highlights. Industrial inspection datasets document the effects of imaging conditions in several ways. Real-IAD records the same product from multiple viewpoints [6], MVTec AD 2 varies the illumination during testing [7], and a photometric stereo dataset images manufactured parts from several lighting directions to reveal local surface relief [9]. For optical communication devices, retaining both images of the same field of view allows changes in appearance to be traced to a particular wire segment, endpoint, or surface region.

The spatial extent of a defect also determines what annotation is needed. DsPCBSD+, for example, uses bounding boxes to locate printed circuit board defects [1]. A box around a defect that follows a thin wire can enclose a large area of undamaged base. Pixel-level labels are needed to determine whether a segmentation includes the wire tip or extends onto the adjacent base. KolektorSDD provides pixel-level annotations for commutator surface defects [2], and MVTec AD and VisA use defect masks to evaluate anomaly localization [3,4]. In optical communication devices, crops of equal size may contain a small defect in one corner, several thin wire segments, or a broad area of surface damage. Preserving the defect outline allows segmentation results to be compared across these shapes and sizes.

An image of the corresponding region on a defect-free device provides a direct reference for assessing differences in assembly. DeepPCB pairs each circuit board inspection image with a defect-free template so that traces can be compared at corresponding locations [8]. For optical communication devices, a similar comparison can reveal an extra wire segment or a change in a component’s outline. Even images of corresponding regions on defect-free devices can differ in texture and position. A single reference pair yields only one segmentation for a given defect, leaving open whether the model would identify the same area with a different reference.

The dataset presented here contains inspection images acquired under coaxial and low-angle ring illumination, reference images of the corresponding regions on defect-free devices, and pixel-level defect masks. Users can compare inspection and reference images under the same illumination or use the same mask to evaluate segmentation with one or both lighting conditions. In the test set, 18 inspection image pairs each have three reference pairs. Each defect therefore has a manual annotation and several examples of the corresponding normal appearance, allowing the effect of reference selection to be evaluated on the same defect.

## 2. Image Acquisition and Annotation

### 2.1 Imaging under coaxial and low-angle ring illumination

The regions inspected include the base surface, mounted components, and interconnect wires. Contamination and scratches on the base or a component are identified by comparison with the color and texture of the surrounding surface. Inspection of fine wires also requires a clear view of their course, endpoints, and position relative to neighboring components. The different shapes of the base and wires affect how clearly each can be seen under a given light. The system in Fig. 1 uses coaxial and low-angle ring illumination to record the same region under two lighting directions [10].

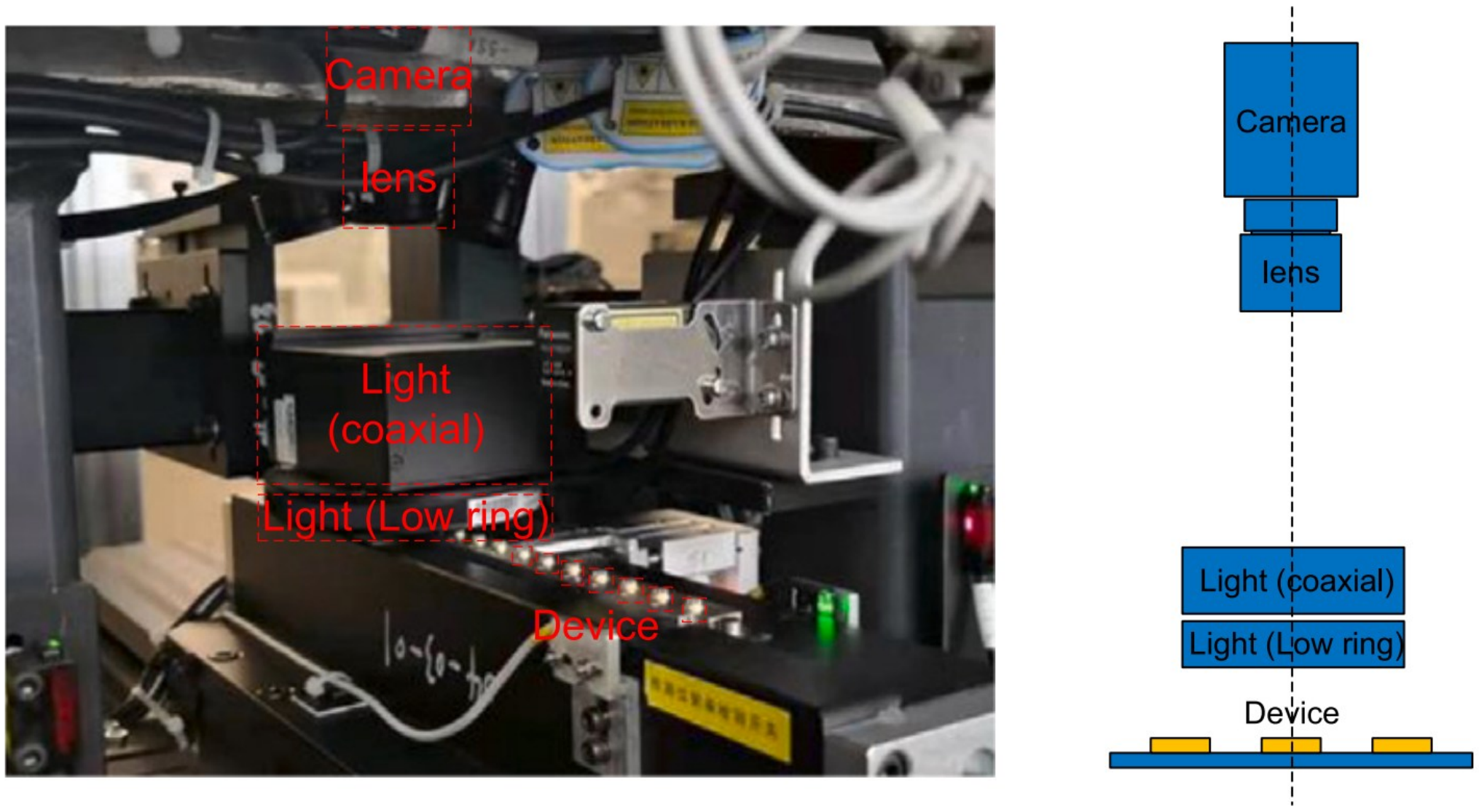

**Fig. 1.** Dual-illumination imaging system for optical communication devices. Left, photograph of the equipment. Right, arrangement of the camera, lens, and two light sources. Source: Fig. 3 of Ref. [10].

Coaxial light illuminates the device along the camera’s optical axis. This reduces shadows caused by height differences between mounted components and the base while preserving component edges and differences in surface color and gray level. Low-angle ring light illuminates the device obliquely from all sides, accentuating surface relief and reflections from wires [10]. In the coaxial inspection image in Fig. 3c, an irregular dark region follows the lower edge of the device. Under ring illumination, several highlights appear within this region, whereas the corresponding edge in the normal reference image is comparatively continuous. The two lighting conditions reveal the outline and internal texture of the anomaly.

RGB images are retained under both lighting conditions for each inspection region and its normal reference region. A component edge or wire can be followed across the two inspection images to see how illumination changes its appearance. To compare the inspection region with its reference, images acquired under the same illumination are used so that color, texture, and local structures can be compared under similar lighting conditions.

## 2.2 Reference region selection and inspection image cropping

The original device images have a resolution of 4608 × 3288 pixels. A single image may include several components, wires, and part of the base. The region to be inspected depends on the structure involved. For component breakage, surface contamination, or an incorrect number of wires, the component and its adjacent connections contain the local information needed for inspection. For crushing damage or scratches on the base, the regions of interest depend on the device batch. Images are therefore cropped around the specific region to be inspected [10].

A region on a defect-free device is first selected as a template. Template matching then locates the corresponding region on the device under inspection [10]. Figure 2a,b shows full-device views under both lighting conditions and examples of the regions located. Each box encloses a component or part of the base edge together with adjacent structures that help establish its position.

Each extracted region is rotated according to the orientation of its minimum-area bounding rectangle and then resized to 256 × 256 pixels [10]. Figure 2c shows one set of crops from the present dataset. Reading across a row shows differences between the reference and inspection regions under the same light. Reading down a column shows how the same region appears under the two lighting conditions.

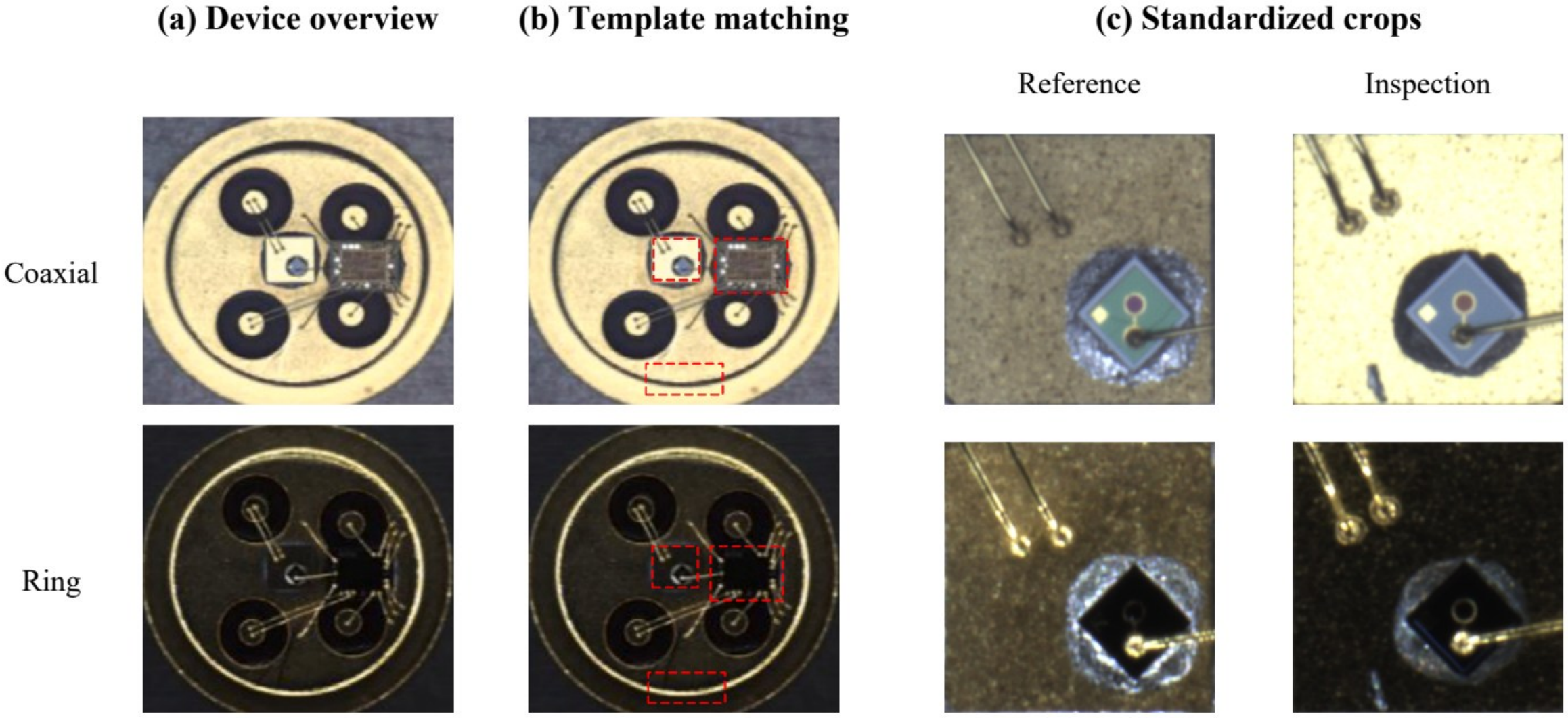

**Fig. 2.** Region localization and cropping under two lighting conditions. (a) Full-device views. (b) Red boxes indicate crop locations identified by template matching. Panels (a) and (b) are from Fig. 4a,b of Ref. [10]. (c) A set of 256 × 256 pixel images from training sample image_00006 in the present dataset. The left column shows the defect-free reference region and the right column shows the inspection region.

## 2.3 Pixel-level defect annotations and their correspondence to the images

Defects were annotated manually and saved as single-channel binary masks [10]. Each mask has the same dimensions as the cropped inspection images (256 × 256 pixels). A pixel value of 1 denotes a defect and 0 denotes background. The two inspection images in each set show the same region and share one defect mask. The reference images show the corresponding region on a defect-free device, helping identify local structures that deviate from its normal appearance.

Figure 3 illustrates how defect outlines vary across regions. In Fig. 3a, the annotation is confined to the upper-left corner and occupies only 1.32% of the crop. In Fig. 3b, the foreground follows several thin wires and their endpoints in the lower left. The exposed base between the wires remains background, so the mask distinguishes closely spaced wire segments. In Fig. 3c, an irregular foreground region along the lower edge of the device covers 30.42% of the crop. In each case, the same mask can be compared pixel by pixel with both inspection images to determine defect location, boundary, and area.

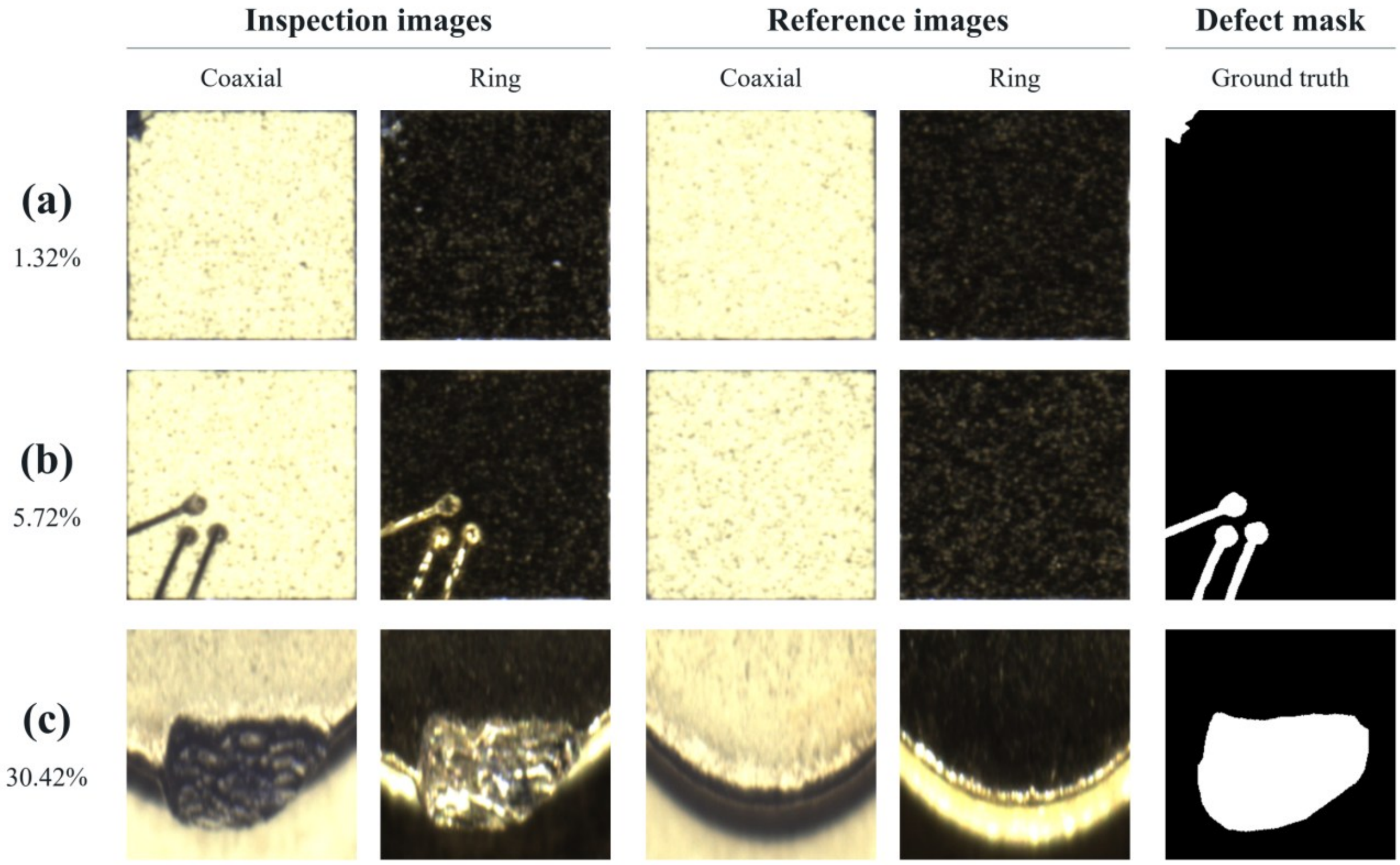

**Fig. 3.** Inspection images, reference images, and defect annotations under two lighting conditions. Each row shows one image set. The first two columns show the inspection images and the next two show the reference images, in each case under coaxial (Coaxial) and low-angle ring (Ring) illumination, respectively. White pixels in the rightmost column denote the defect. Percentages on the left give the defect area as a fraction of the crop.

# 3. Dataset Composition

## 3.1 File organization and image counts

Each of the 688 image sets comprises five BMP files: four RGB images and one single-channel defect mask, for a total of 3,440 files. The train and test directories contain the training and test sets, respectively. In both directories, detect holds the inspection images, standard holds the reference images, and label holds the masks. Both detect and standard have subdirectories named coaxial illumination and low-angle ring illumination. Within each split, the five files with the same name form one set. For example, loading test sample image_00030.bmp requires the file of that name from each of the five locations under test. Filenames can recur across splits, and test indices are nonconsecutive, so files are identified by their directory and actual filename.

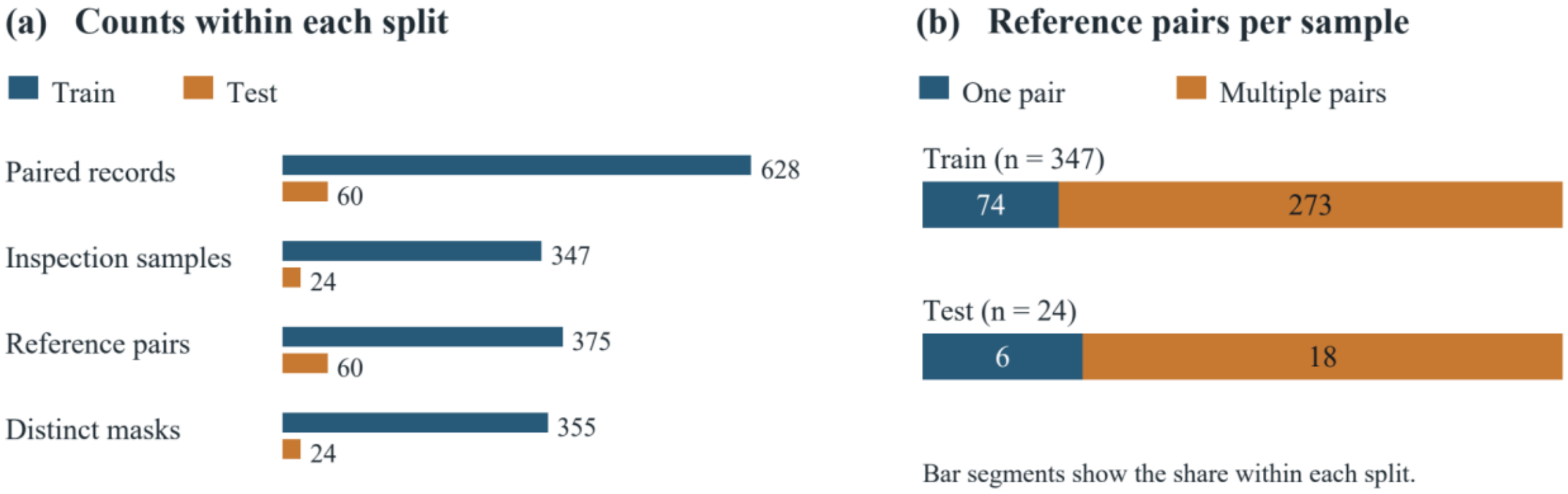

**Fig. 4.** Composition of the training and test sets. (a) Counts of complete image sets, distinct inspection pairs, distinct reference pairs, and distinct masks. (b) Proportions of inspection pairs with one or multiple reference pairs. Numbers inside the bars give the corresponding counts.

An inspection pair can be combined with different reference pairs. Figure 4 therefore reports complete image sets and distinct inspection pairs separately. The 628 training sets contain 347 distinct inspection pairs, of which 273 have multiple references. The 60 test sets contain 24 distinct inspection pairs. Of these, 18 have three reference pairs each and six have one each. One inspection pair appears in both splits, giving 370 distinct inspection pairs across the dataset.

## 3.2 Three reference pairs for the same inspection image pair

Figure 5 shows the three reference pairs associated with the inspection images in Fig. 3b, designated R1, R2, and R3. Each pair contains one coaxial image and one low-angle ring image. In the experiment, each reference pair is used in turn, and all three segmentations are evaluated against the same defect mask shown in Fig. 3b.

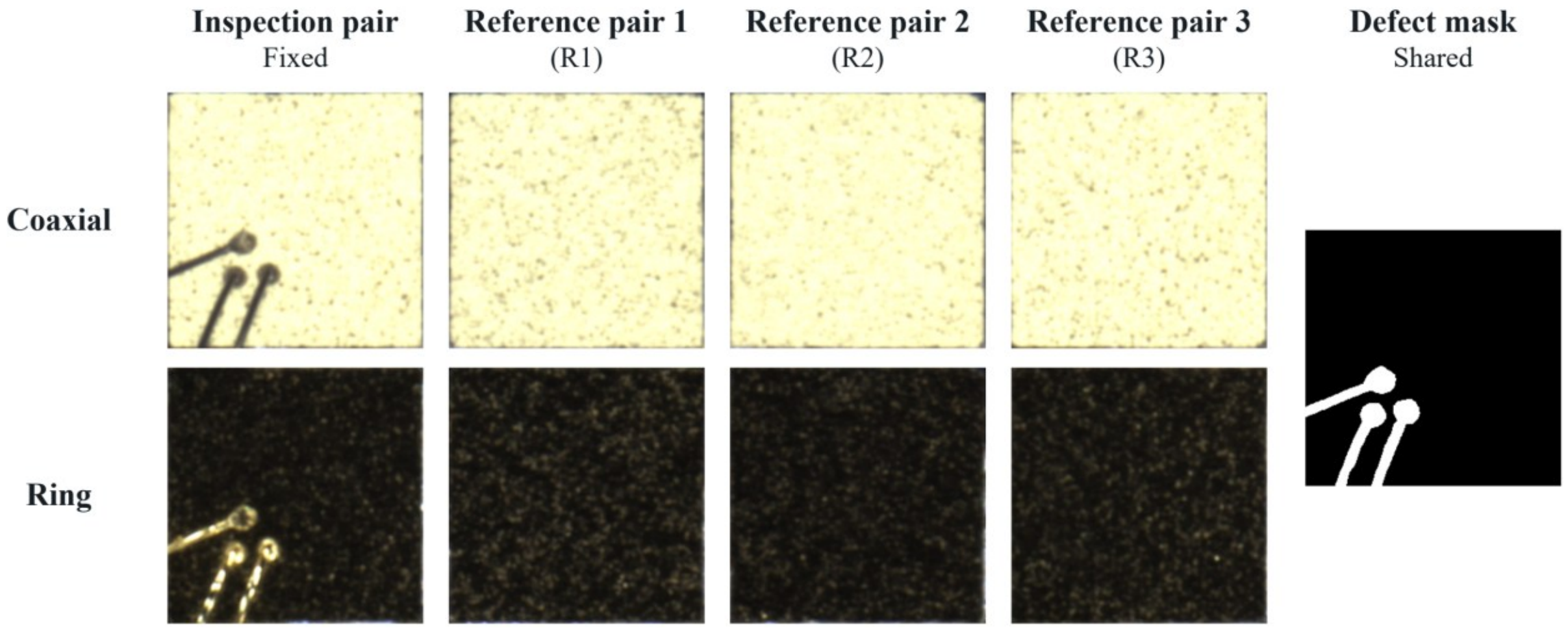

**Fig. 5.** Reference pairs for the inspection images in Fig. 3b. R1, R2, and R3 are from test samples image_00030, image_00031, and image_00032, respectively. The rows show coaxial and low-angle ring illumination. The shared defect mask is shown on the right.

## 3.3 Defect area and location within the image

Among the 18 inspection pairs with three references each, defect areas range from 233 to 19,939 pixels. The median area is 2,476 pixels, or 3.78% of the crop. For six pairs, the defect occupies less than 2% of the image (Fig. 6a). Aligning the 18 masks by image coordinates shows where the defects occur within the crops (Fig. 6b).

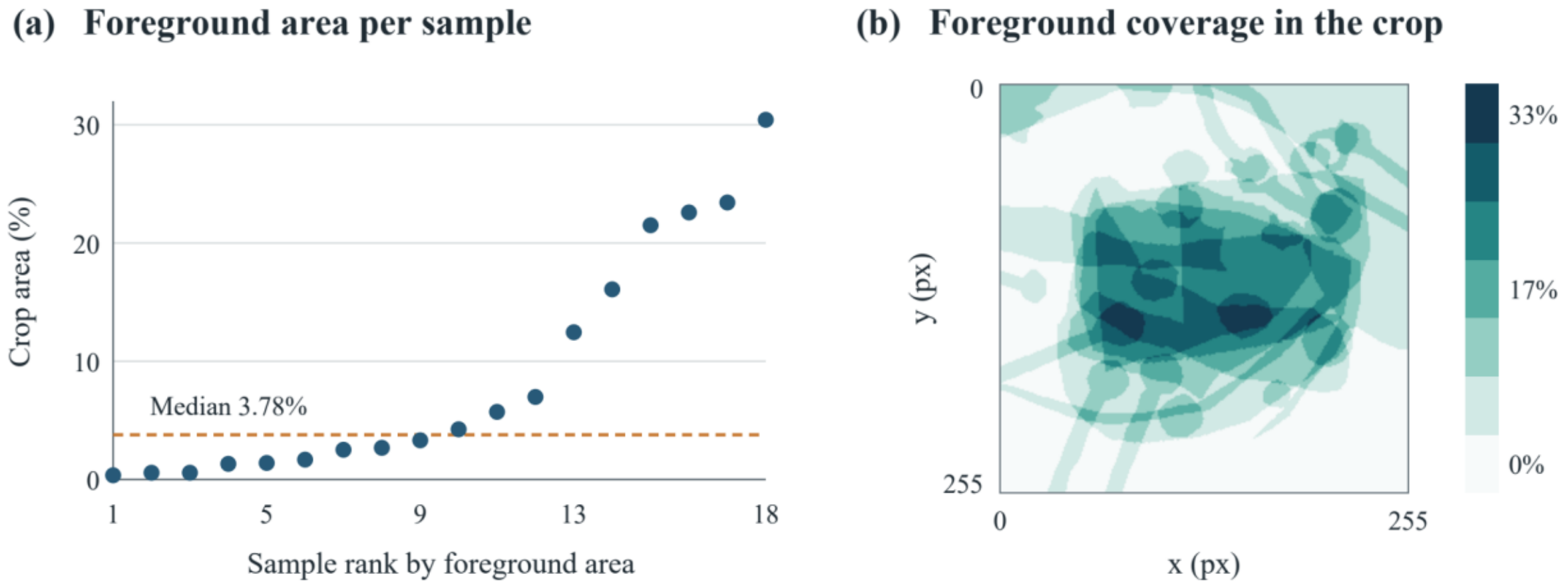

**Fig. 6.** Defect area and location for the 18 inspection pairs with three references each. (a) Defect areas in ascending order. The dashed line marks the median. (b) At each pixel, color indicates the fraction of the 18 masks that label that location as defective. The maximum is 6/18 (33.3%).

# 4. Technical Validation

All 688 image sets contain four images and one nonempty defect mask. Using U-Net [12] as the baseline, we calculated foreground IoU and Dice scores for each set and averaged them separately within the original training and test directories. Mean foreground IoU and Dice were 0.574 and 0.687 for the 628 training-directory sets and 0.563 and 0.673 for the 60 test-directory sets, respectively.

## 4.1 Effect of reference selection on defect segmentation

For the 18 inspection pairs with three references each, we held the model weights fixed and performed segmentation separately with R1, R2, and R3. In each run, the two inspection images and the two selected reference images were concatenated along the channel dimension to form a 12-channel U-Net input. This yielded three predicted masks per inspection pair and 54 predictions in total. All three predictions for each inspection pair were evaluated against the same manual annotation (Fig. 7a).

Of the sets in the training directory, 534 were used for training and 94 for validation. All sets sharing an inspection pair were assigned to the same split. Input images were resized to 128 × 128 pixels. Validation results were used to select the model weights from epoch 16 and a threshold of 0.25. Model output scores were bilinearly interpolated to the annotation resolution, converted to probabilities with a sigmoid function, and thresholded to generate binary prediction masks.

For inspection pair $i$, let $G_i$ denote the manually annotated defect region. With reference pair $r$, the predicted defect region is $P_{ir}$. Foreground intersection over union (IoU) measures the overlap between the prediction and the annotation.

$$\mathrm{IoU}_{ir} = \frac{|P_{ir} \cap G_i|}{|P_{ir} \cup G_i|}, \quad r = 1,2,3$$

For each inspection pair, the difference between the highest and lowest of the three IoU scores measures how much the score changes with the reference pair.

$$\Delta_i = \max_{r=1,2,3} \mathrm{IoU}_{ir} - \min_{r=1,2,3} \mathrm{IoU}_{ir}$$

We also recorded the mean and minimum of the three foreground IoU scores for each inspection pair. To measure agreement among the predicted defect regions, we averaged the three pairwise IoU values between predicted masks. If both masks in a comparison were empty, their pairwise IoU was defined as 1.

Figure 7b shows all three foreground IoU scores for each of the 18 inspection pairs. The median within-pair range was 0.056, with the middle half of the ranges falling between 0.011 and 0.164 (Table 1). For the smallest defect (233 pixels), the scores were 0.523, 0.745, and 0.841, a range of 0.318. By comparison, all three scores for the inspection pair in Fig. 5 lay between 0.769 and 0.772, indicating little change in segmentation score with reference selection for this pair.

**Table 1.** Segmentation results for the same inspection pair evaluated with three reference pairs

| Segmentation metric | All 18 inspection pairs |
| --- | --- |
| Mean foreground IoU across references | 0.680 [0.467, 0.731] |
| Minimum foreground IoU across references | 0.554 [0.386, 0.691] |
| Range of foreground IoU across references | 0.056 [0.011, 0.164] |
| Mean pairwise IoU between predictions | 0.834 [0.692, 0.977] |

Values are medians across inspection pairs. Brackets give the first and third quartiles.

In the bottom row of Fig. 7c, all three predicted masks are empty. The model missed the annotated defect with every reference pair, so all three foreground IoU scores and their range were zero.

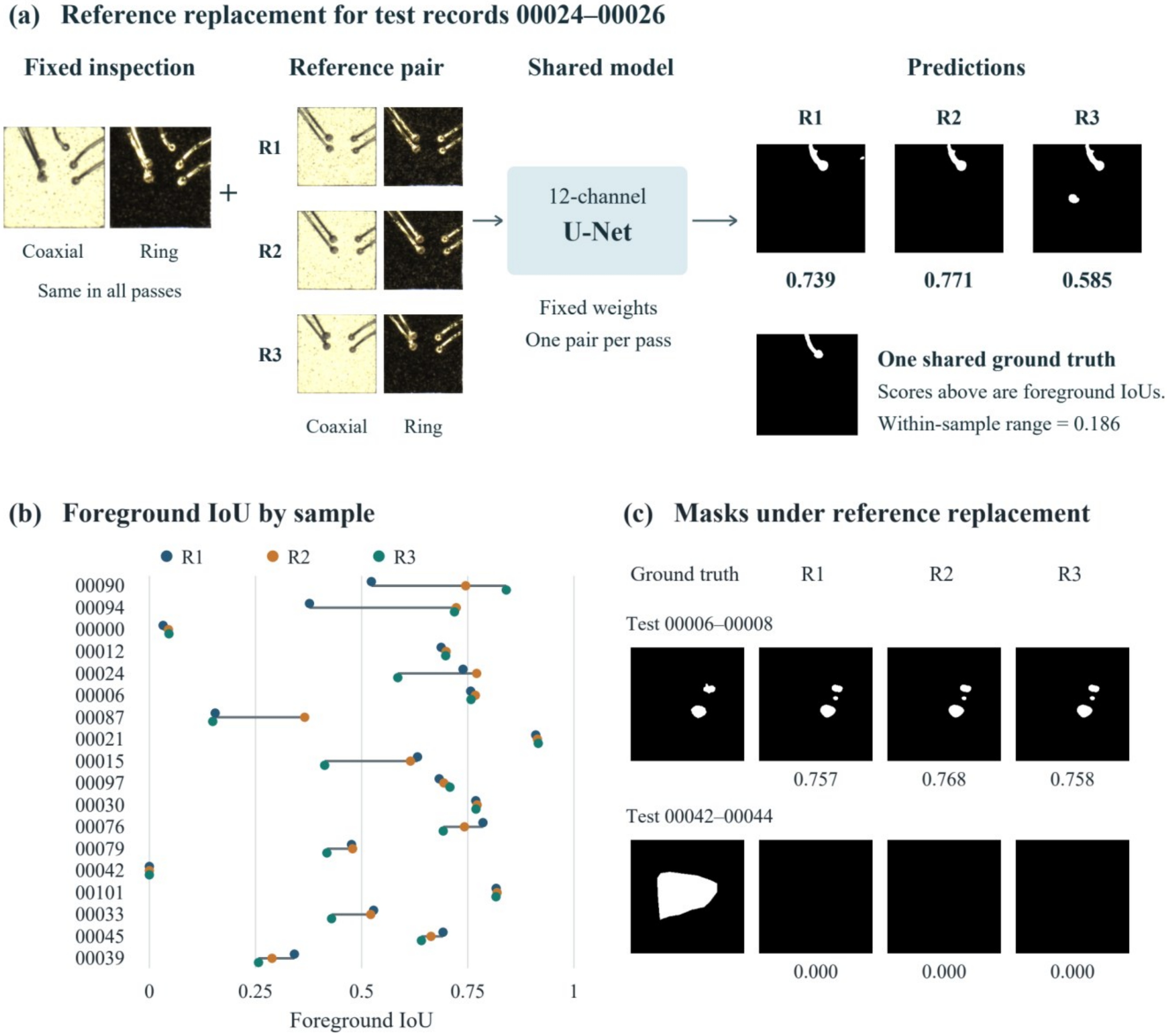

**Fig. 7.** Reference replacement experiment and segmentation results. (a) Test samples 00024–00026 share an inspection pair. R1, R2, and R3 are used in turn, and each prediction on the right is compared with the same manual annotation below. (b) Each row represents one inspection pair, labeled on the left with its first test file index. The three points represent the foreground IoU scores. The line spans the lowest and highest scores. (c) Manual annotations and predictions for two additional inspection pairs.

## 5. Data Access and Usage

For the dataset, see ScienceDB (https://doi.org/10.57760/sciencedb.01f6y) or Google Drive.

When creating a new training/validation split, assign all sets sharing an inspection pair to the same partition. To compare lighting conditions, use the coaxial images, the ring-light images, or all four images, and evaluate each configuration against the same defect mask.